\documentclass{article}
\usepackage{iftex}
\RequireXeTeX
\makeatletter
\PassOptionsToPackage{numbers,sort&compress}{natbib}

\RequirePackage{natbib}
\RequirePackage[letterpaper]{geometry}
\AtBeginDocument{\newgeometry{textheight=9in,textwidth=5.5in,top=1in,
    headheight=12pt,headsep=25pt,footskip=30pt}}
\renewcommand{\normalsize}{\@setfontsize\normalsize\@xpt\@xipt
  \abovedisplayskip      7\p@ \@plus 2\p@ \@minus 5\p@
  \abovedisplayshortskip \z@ \@plus 3\p@
  \belowdisplayskip      \abovedisplayskip
  \belowdisplayshortskip 4\p@ \@plus 3\p@ \@minus 3\p@
}
\normalsize
\renewcommand{\small}{\@setfontsize\small\@ixpt\@xpt
  \abovedisplayskip      6\p@ \@plus 1.5\p@ \@minus 4\p@
  \abovedisplayshortskip \z@ \@plus 2\p@
  \belowdisplayskip      \abovedisplayskip
  \belowdisplayshortskip 3\p@ \@plus 2\p@ \@minus 2\p@
}

\renewcommand{\large}{\@setfontsize\large\@xiipt{14}}
\renewcommand{\Large}{\@setfontsize\Large\@xivpt{16}}
\renewcommand{\LARGE}{\@setfontsize\LARGE\@xviipt{20}}
\renewcommand{\huge}{\@setfontsize\huge\@xxpt{23}}
\renewcommand{\Huge}{\@setfontsize\Huge\@xxvpt{28}}

\renewcommand{\section}{\@startsection{section}{1}{\z@}{-2.0ex \@plus -0.5ex \@minus -0.2ex}{1.5ex \@plus 0.3ex \@minus 0.2ex}{\large\bf\raggedright}}
\renewcommand{\subsection}{\@startsection{subsection}{2}{\z@}{-1.8ex \@plus -0.5ex \@minus -0.2ex}{0.8ex \@plus 0.2ex}{\normalsize\bf\raggedright}}
\renewcommand{\subsubsection}{\@startsection{subsubsection}{3}{\z@}{-1.5ex \@plus -0.5ex \@minus -0.2ex}{0.5ex \@plus 0.2ex}{\normalsize\bf\raggedright}}
\renewcommand{\paragraph}{\@startsection{paragraph}{4}{\z@}{1.5ex \@plus 0.5ex \@minus 0.2ex}{-1em}{\normalsize\bf}}
\renewcommand{\subparagraph}{\@startsection{subparagraph}{5}{\z@}{1.5ex \@plus 0.5ex \@minus 0.2ex}{-1em}{\normalsize\bf}}

\AtBeginDocument{\setlength{\@fptop}{0pt}\setlength{\@fpsep}{12pt plus 2pt minus 2pt}\setlength{\@fpbot}{0pt plus 1fil}}

\renewenvironment{table}
  {\setlength{\abovecaptionskip}{\z@}\setlength{\belowcaptionskip}{7\p@}\@float{table}}
  {\end@float}
\renewcommand{\footnoterule}{\kern-3\p@ \hrule width 12pc \kern 2.6\p@}
\def\@listi{\leftmargin\leftmargini}
\def\@listii{\leftmargin\leftmarginii
  \labelwidth\leftmarginii \advance\labelwidth-\labelsep
  \topsep 2\p@ \@plus 1\p@ \@minus 0.5\p@
  \parsep 1\p@ \@plus 0.5\p@ \@minus 0.5\p@
  \itemsep\parsep}
\def\@listiii{\leftmargin\leftmarginiii
  \labelwidth\leftmarginiii \advance\labelwidth-\labelsep
  \topsep 1\p@ \@plus 0.5\p@ \@minus 0.5\p@
  \parsep\z@ \partopsep 0.5\p@ \@plus 0\p@ \@minus 0.5\p@
  \itemsep\topsep}
\def\@listiv{\leftmargin\leftmarginiv
  \labelwidth\leftmarginiv \advance\labelwidth-\labelsep}
\def\@listv{\leftmargin\leftmarginv
  \labelwidth\leftmarginv \advance\labelwidth-\labelsep}
\def\@listvi{\leftmargin\leftmarginvi
  \labelwidth\leftmarginvi \advance\labelwidth-\labelsep}

\renewcommand{\maketitle}{\par
  \begingroup
    \renewcommand{\thefootnote}{\fnsymbol{footnote}}\renewcommand{\@makefnmark}{\hbox to \z@{$^{\@thefnmark}$\hss}}\long\def\@makefntext##1{\parindent 1em\noindent
      \hbox to 1.8em{\hss $\m@th ^{\@thefnmark}$}##1}\thispagestyle{reporttitle}\@maketitle
    \@thanks
  \endgroup
  \let\maketitle\relax
  \let\thanks\relax
}
\newcommand{\tr@toptitlebar}{\hbox to \linewidth{\tr@headerbrand\hfil\tr@headertype}\vskip 3\p@
  \hrule height 4\p@ \vskip 0.25in \vskip -\parskip}
\newcommand{\tr@bottomtitlebar}{\vskip 0.29in \vskip -\parskip
  \hrule height 1\p@ \vskip 0.09in}
\renewenvironment{abstract}
  {\vskip 0.075in\centerline{\large\bf Abstract}\vspace{0.5ex}\begin{quote}}
  {\par\end{quote}\vskip 1ex}

\RequirePackage[T1]{fontenc}
\RequirePackage{amsmath,amsfonts}
\RequirePackage{graphicx,booktabs}
\RequirePackage{microtype}
\RequirePackage{xcolor}
\RequirePackage{colortbl}
\RequirePackage{keyval}
\RequirePackage{fancyhdr}
\RequirePackage{hyperref}
\hypersetup{hidelinks,bookmarksnumbered=true}
\newcommand{\tr@brand}{Research}
\newcommand{\tr@reporttype}{Technical Report}
\newcommand{\tr@subtitle}{}
\definecolor{ReportAccent}{HTML}{175B6A}
\definecolor{ReportMuted}{HTML}{59636B}

\newcommand{\ReportBrand}{\tr@brand}
\define@key{techreport}{brand}{\renewcommand{\tr@brand}{#1}}
\define@key{techreport}{title}{\title{#1}}
\define@key{techreport}{subtitle}{\renewcommand{\tr@subtitle}{#1}}
\define@key{techreport}{author}{\author{#1}}
\define@key{techreport}{report-type}{\renewcommand{\tr@reporttype}{#1}}
\define@key{techreport}{accent}{\definecolor{ReportAccent}{HTML}{#1}}
\newcommand{\ReportSetup}[1]{\setkeys{techreport}{#1}}

\ExplSyntaxOn
\seq_new:N \g_tr_authors_seq
\seq_new:N \g_tr_author_names_seq
\seq_new:N \g_tr_affiliations_seq
\int_new:N \l_tr_author_columns_int
\int_new:N \l_tr_affiliation_columns_int
\dim_new:N \l_tr_author_width_dim
\NewDocumentCommand \ReportAuthor { m m }
  {
    \seq_gput_right:Nn \g_tr_authors_seq { \tr_author_cell:nn {#1} {#2} }
    \seq_gput_right:Nn \g_tr_author_names_seq {#1}
  }
\NewDocumentCommand \ReportAffiliation { m m }
  {
    \seq_gput_right:Nn \g_tr_affiliations_seq
      { \textsuperscript{#1}\,#2 }
  }
\NewExpandableDocumentCommand \ReportAuthorNames { }
  {
    \seq_if_empty:NTF \g_tr_author_names_seq
      { \@author }
      { \seq_use:Nn \g_tr_author_names_seq {,~} }
  }
\cs_new_protected:Npn \tr_author_cell:nn #1#2
  {
    \parbox[t]{\l_tr_author_width_dim}
      {
        \centering\normalfont\fontsize{11}{14}\selectfont\bfseries
        \strut#1\tl_if_blank:nF {#2} {\textsuperscript{#2}}\strut\par
      }
  }
\NewDocumentCommand \ReportAuthorBlock { }
  {
    \group_begin:
      \centering\parindent=0pt\parskip=0pt
      \seq_if_empty:NTF \g_tr_authors_seq
        { {\normalsize\bfseries\@author\par} }
        {

          \int_set:Nn \l_tr_author_columns_int
            { \int_compare:nNnTF {\seq_count:N \g_tr_authors_seq} > {6} {4} {3} }
          \dim_set:Nn \l_tr_author_width_dim
            { \linewidth / \l_tr_author_columns_int }
          \seq_map_indexed_inline:Nn \g_tr_authors_seq
            {
              ##2
              \int_compare:nNnF {##1} = {\seq_count:N \g_tr_authors_seq}
                {
                  \int_compare:nNnTF
                    {\int_mod:nn {##1} {\l_tr_author_columns_int}} = {0}
                    {\par\vspace{5pt}}
                    {\hspace{0pt}}
                }
            }
          \par
        }
      \seq_if_empty:NF \g_tr_affiliations_seq
        {
          \vspace{9pt}

          \int_set:Nn \l_tr_affiliation_columns_int {3}
          \parbox[t]{\linewidth}
            {
              \centering\normalfont\normalsize
              \seq_map_indexed_inline:Nn \g_tr_affiliations_seq
                {
                  ##2
                  \int_compare:nNnF {##1} = {\seq_count:N \g_tr_affiliations_seq}
                    {
                      \int_compare:nNnTF
                        {\int_mod:nn {##1} {\l_tr_affiliation_columns_int}} = {0}
                        {\par\vspace{2pt}}
                        {\hspace{1.5em}}
                    }
                }
            }
          \par
        }
    \group_end:
  }
\ExplSyntaxOff

\renewcommand{\@maketitle}{\vbox{\hsize\textwidth
    \linewidth\hsize
    \vskip 0.1in
    \tr@toptitlebar
    \centering
    {\LARGE\bfseries\@title\par}\ifx\tr@subtitle\@empty\else
      \vskip 7pt
      {\large\normalfont\tr@subtitle\par}\fi
    \tr@bottomtitlebar
    \vskip 14pt
    \ReportAuthorBlock
    \vskip 0.3in \@minus 0.1in
  }}

\newcommand{\tr@headerbrand}{{\normalfont\small\sffamily\bfseries\textcolor{ReportAccent}{\tr@brand}}}
\newcommand{\tr@headertype}{{\normalfont\small\scshape\textcolor{ReportMuted}{\tr@reporttype}}}

\newcommand{\tr@pagestyle}{\fancyhf{}\fancyhead[L]{\tr@headerbrand}\fancyhead[R]{\tr@headertype}\fancyfoot[C]{\normalfont\small\thepage}\renewcommand{\headrulewidth}{0.4pt}\renewcommand{\footrulewidth}{0pt}}
\fancypagestyle{report}{\tr@pagestyle}
\fancypagestyle{plain}{\tr@pagestyle}
\fancypagestyle{reporttitle}{\fancyhf{}\fancyfoot[C]{\normalfont\small\thepage}\renewcommand{\headrulewidth}{0pt}\renewcommand{\footrulewidth}{0pt}}

\AtBeginDocument{\pagestyle{report}\hypersetup{
    pdftitle={\@title},
    pdfauthor={\ReportAuthorNames},
    pdfsubject={\tr@reporttype}
  }}
\makeatother
\usepackage{longtable}
\usepackage[acronym]{glossaries}
\glsdisablehyper
\newacronym{ai}{AI}{artificial intelligence}
\newacronym{rl}{RL}{reinforcement learning}
\newacronym{pomdp}{POMDP}{partially observable Markov decision process}
\newacronym{llm}{LLM}{Large Language Model}
\newacronym{hpc}{HPC}{high-performance computing}
\newacronym{dag}{DAG}{directed acyclic graph}
\newacronym{rsi}{RSI}{recursive self-improvement}
\newacronym{nr}{NR}{not reported}

\DeclareRobustCommand{\clotho}{\ProductNameStyle{Clotho}}
\DeclareRobustCommand{\ClothoVersion}{\ProductNameStyle{Clotho-v1.0}}
\DeclareRobustCommand{\ClothoVersionFamily}{\ProductNameStyle{Clotho-v1.x}}
\DeclareRobustCommand{\ClothoLibrary}{\ProductNameStyle{Clotho Library}}
\DeclareRobustCommand{\ClothoEngine}{\ProductNameStyle{Clotho Engine}}
\DeclareRobustCommand{\ClothoHPCBridge}{\ProductNameStyle{Clotho HPC-Bridge}}

\newcommand{\ClothoEngineSymbol}{\mathcal{E}}
\newcommand{\ClothoLibrarySymbol}{\mathcal{L}}

\newcommand{\ReportAcronymShort}[1]{\glsentryshort{#1}}
\newcommand{\ReportAcronymLong}[1]{\glsentrylong{#1}}

\DeclareRobustCommand{\AI}{\ReportAcronym{ai}{}}
\DeclareRobustCommand{\LLM}{\ReportAcronym{llm}{}}
\DeclareRobustCommand{\HPC}{\ReportAcronym{hpc}{}}
\DeclareRobustCommand{\RL}{\ReportAcronym{rl}{}}
\DeclareRobustCommand{\HPCFull}{\ReportAcronymFull{hpc}{}}

\ReportSetup{
  brand  = {TokenTok},
  title  = {\ClothoVersionFamily{}: Harness Learning as\texorpdfstring{\\}{ }World Model Refinement from Expert Feedback},
  subtitle = {},
  report-type = {Technical Report},
  accent = {175B6A}
}
\ReportAffiliation{1}{TokenTok Ltd}
\ReportAffiliation{2}{University of Edinburgh}
\ReportAffiliation{3}{Tsinghua University}
\ReportAffiliation{4}{National University of Singapore}
\ReportAffiliation{5}{University of Macau}
\ReportAffiliation{6}{Independent Researcher}

\ReportAuthor{Thomas Yang}{1}
\ReportAuthor{Quanyi Li}{1,4}
\ReportAuthor{Huanrong Liu}{5}
\ReportAuthor{Beining Yang}{1,2}
\ReportAuthor{Xudong Chen}{1}
\ReportAuthor{Runfa Chen}{1,3}
\ReportAuthor{Fangyu Wan}{1}
\ReportAuthor{Kun Shao}{6}
\ReportAuthor{Jiayi Li}{1}
\ReportAuthor{Shangmin Guo}{1}

\begin{document}
\maketitle

\begin{abstract}
Life scientists need to turn scientific questions and data into reliable analyses, but assembling specialised tools and managing computational workflows remain substantial barriers.
We introduce \clotho{}, a scalable and evolving agentic workbench for the life sciences.
To improve scientific reliability and efficiency, we propose harness learning, which uses expert feedback to refine the agent's implicit world model of how research contexts and actions lead to outcomes while keeping the base model parameters fixed.
The method cycles through feedback audit, harness modification, independent review and validation, accumulating evidence and lessons to guide subsequent learning rounds.
Before learning, Clotho-v1.0 using DeepSeek V4 Flash achieves 76.67\% overall accuracy on BioMysteryBench; after learning, our agent reaches 82.22\% on the same benchmark, and we observe shorter task runtimes.
At the moment, we are looking forward to broader collaboration to advance this work.
\end{abstract}
\section{Introduction}
\label{sec:introduction}
Recent models such as GPT-6 Astra and Claude Opus~5.5 enable coding agents to undertake complex computational tasks~\citep{openai2026gpt6astra,anthropic2026opus55}.
In the life sciences, computational analysis draws on a large and diverse ecosystem of specialised software and data resources~\citep{mendes2026biotools}.
Turning these resources into reliable analyses requires selecting suitable tools, configuring runtime environments, connecting workflows, and diagnosing failures~\citep{langer2025nfcore}.
These demands can be particularly challenging for researchers with limited computational experience~\citep{patel2026usability}.
Recent work has demonstrated agents that propose and execute single-cell analyses, providing concrete evidence that these capabilities can support computational biology~\citep{alber2026cellvoyager}.
Together, these developments create an opportunity to help life scientists carry out tool-intensive dry-lab work and reduce the effort required to translate scientific questions into computational analyses.

Researchers need to delegate entire analyses while retaining control over methods and presentation.
Anthropic's Claude Science already brings scientific tools and computing resources into one environment~\citep{anthropic2026claudescience}.
Yet OpenAI found that \AI{} agents evaluated on computational biology tasks could make partial progress but still fail to reach a correct conclusion~\citep{openai2026genebenchpro}.
The gap we address is reliable end-to-end completion paired with continual adaptation.
An effective workbench must select suitable methods, adapt to unexpected results and verify conclusions against the data.
It must also use researchers' feedback to update its scientific knowledge base, skills, rules and reusable workflows, and to refine how it uses tools, coordinates tasks and presents results.

To address this gap, we introduced \clotho{}, a scalable agentic workbench that helps life scientists complete computational research tasks, especially omics analysis.
Researchers can manage their data, code and run analyses, inspect figures and tables, export reports, and request revisions through feedback.
Drawing on research into world models in agents~\citep{guo2025world,richens2025general}, we view the agent itself as a world model of scientific research.
This world model represents how research contexts and actions lead to outcomes.
We define the agent as a base \LLM{} plus a harness.
Section~\ref{sec:problem-setting} formalises these components and their composition.
We believe both components should contribute to an accurate world model, which should be continually corrected as the system interacts with the world.
In our system, these interactions provide two sources of feedback: execution results and errors from the computing environment, and scientific judgement and corrections from researchers.
We therefore propose \emph{harness learning}, a method that uses this feedback to refine the agent's internal world model through changes to the harness.
This approach aims to guide subsequent actions and retain useful corrections for future research tasks without retraining the base \LLM{}.

\begingroup
\hyphenpenalty=10000
We launched \ClothoVersion{} on 1~August~2026 and refined the harness using expert feedback collected up to 1~October~2026.
In our single-blind online A/B test, V1.1 averaged \textbf{14\% less time} and \textbf{20\% fewer user interventions} per task than V1.0.
On BioMysteryBench, \textbf{harness learning raised accuracy from 76.67\% to 82.22\%} by refining \ClothoLibrary{} without changing the base model.
With \textbf{DeepSeek V4 Flash}, \clotho{} came within 1.48 percentage points of Claude Fable~5.2's published score (Table~\ref{tab:biomystery-comparators}).
\par
\endgroup
\section{\clotho{}: A Scalable and Evolving Life Science Workbench}
\label{sec:system}
\begin{figure}[htbp]
  \centering
  \includegraphics[width=\linewidth]{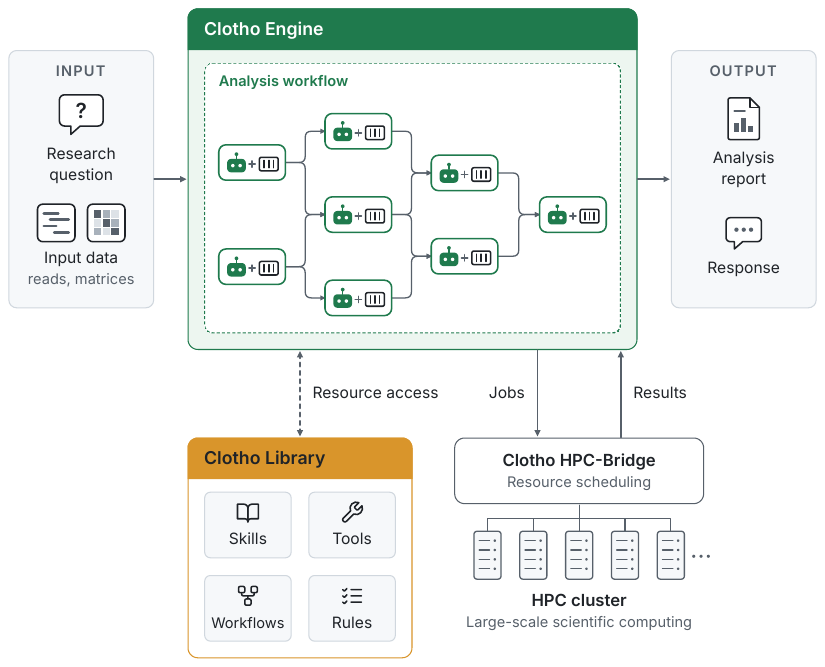}
  \caption{\clotho{} system architecture. \ClothoEngine{} orchestrates analysis workflows, drawing on \ClothoLibrary{} and accessing \HPCFull{} clusters through \ClothoHPCBridge{}.}
  \label{fig:system-architecture}
\end{figure}

\subsection{Problem Setting}
\label{sec:problem-setting}
We model an agent's task as a \gls{pomdp}, following the \gls{rl} framework~\citep{sutton2018reinforcement}.
A state $s_t\in\mathcal{S}$ is a complete representation of the world at time step $t$.
The agent receives a tokenised observation $o_t=\Omega(s_t)\in\mathcal{O}\subseteq\mathcal{V}^{*}$, where $\mathcal{V}$ is a token vocabulary and $\mathcal{V}^{*}$ its finite sequences.
The action space $\mathcal{A}\subseteq\mathcal{V}^{*}$ comprises the actions the agent can execute, each represented by a token sequence.
The transition dynamics $T$ give the next-state distribution for an action $a_t\in\mathcal{A}$: $s_{t+1}\sim T(\cdot\mid s_t,a_t)$.

The agent is a policy $\pi:\mathcal{O}^{*}\rightarrow\Delta(\mathcal{A})$, mapping an observation history $o_{0:t}$ to a distribution over actions.
For agents based on an \gls{llm}, the policy $\pi_{\theta,H}$ is jointly determined by two components~\citep{grace2026demystifying}:
\begin{enumerate}
\item \textbf{Autoregressive \gls{llm}.} The model defines a next-token predictor $f_{\theta}:\mathcal{V}^{*}\rightarrow\Delta(\mathcal{V})$ with parameters $\theta$. For a context $x_{1:i}\in\mathcal{V}^{*}$ constructed by the harness, $f_{\theta}(x_{1:i})$ gives the distribution over the next token. Each subsequent prediction also depends on the tokens generated so far. With a fixed decoding rule and a finite generation budget, this process induces a distribution $P_{\theta}(\cdot\mid x_{1:i})$ over response sequences.
\item \textbf{Harness.} The harness $H$ connects the model to the agent's observation and action interfaces. We represent its role in each interaction by two functions, an input map $h_{\mathrm{in}}$ and an output map $h_{\mathrm{out}}$:
\begin{equation}
  h_{\mathrm{in}}:\mathcal{O}^{*}\rightarrow\mathcal{V}^{*},
  \qquad
  h_{\mathrm{out}}:\mathcal{V}^{*}\rightarrow\mathcal{A}.
  \label{eq:harness-maps}
\end{equation}
\end{enumerate}

The input map $h_{\mathrm{in}}$ constructs the context $x_{1:i}$ from the observation history $o_{0:t}$, instructions, memory and domain knowledge.
Given this context, the \gls{llm} generates a response $y_{1:j}\in\mathcal{V}^{*}$ according to $P_{\theta}(\cdot\mid x_{1:i})$.
The output map $h_{\mathrm{out}}$ converts the response into an action $a_t$ sent to the environment.
Formally, at each step,
\begin{equation}
  x_{1:i}=h_{\mathrm{in}}(o_{0:t}),
  \qquad y_{1:j}\sim P_{\theta}(\cdot\mid x_{1:i}),
  \qquad a_t=h_{\mathrm{out}}(y_{1:j}).
  \label{eq:agent-interaction}
\end{equation}
Together, the \gls{llm} and the two maps induce the agent's policy:
\begin{equation}
  \pi_{\theta,H}(a\mid o_{0:t})
  =\Pr_{y_{1:j}\sim P_{\theta}(\cdot\mid h_{\mathrm{in}}(o_{0:t}))}
    \!\left[h_{\mathrm{out}}(y_{1:j})=a\right].
  \label{eq:agent-policy}
\end{equation}
This abstraction describes the observable input--action relation; a stateful execution loop is represented through its recorded history.

\subsection{Implicit World Model and Feedback}
\label{sec:implicit-world-model}

Following \citet{guo2025world}, we view the complete agent as containing an \emph{implicit world model} and treat agent training as world-model refinement. We define this model functionally as
\begin{equation}
  W_{\theta,H}:\mathcal{O}^{*}\times\mathcal{A}\rightarrow\Delta(\mathcal{O}),
  \label{eq:implicit-world-model}
\end{equation}
where $W_{\theta,H}(o'\mid o_{0:t},a)$ is the agent's predicted probability of receiving observation $o'$ after taking action $a$, given its observation history $o_{0:t}$. The \gls{llm} and its harness jointly encode this predictive understanding. Harness updates can therefore revise the predictions available to the agent while $\theta$ remains fixed.

Inspired by \citet{richens2025general}, we regard the fidelity of this model as a key constraint on the agent's ability to complete multistep tasks. We further hypothesise that correcting its predictions can improve \emph{token efficiency}, reducing the tokens needed to reach a correct result by avoiding unproductive reasoning and repeated attempts.

We treat corrective interventions from expert users as \textbf{signals} that this world model may be inaccurate or incomplete.
Such corrections can reveal mistaken assumptions, unexpected outcomes or missing research constraints.
They motivate checking and revising the agent's predictions, with validated corrections retained through updates to $H$.

We distinguish two sources of feedback for this refinement:
\begin{enumerate}
\item \textbf{Environmental feedback.} Observations from real datasets, scientific tools and computational infrastructure provide evidence about the actual consequences of the agent's actions.
\item \textbf{Expert feedback.} Life scientists correct assumptions and interpretations, supply missing scientific context, and clarify objectives and constraints.
\end{enumerate}
Observed outcomes can reveal errors in the agent's predictions, while expert feedback helps explain why they occurred.
Section~\ref{sec:workflow} shows how we use both to guide and evaluate harness learning.

\begin{figure}[htbp]
  \centering
  \includegraphics[width=\linewidth]{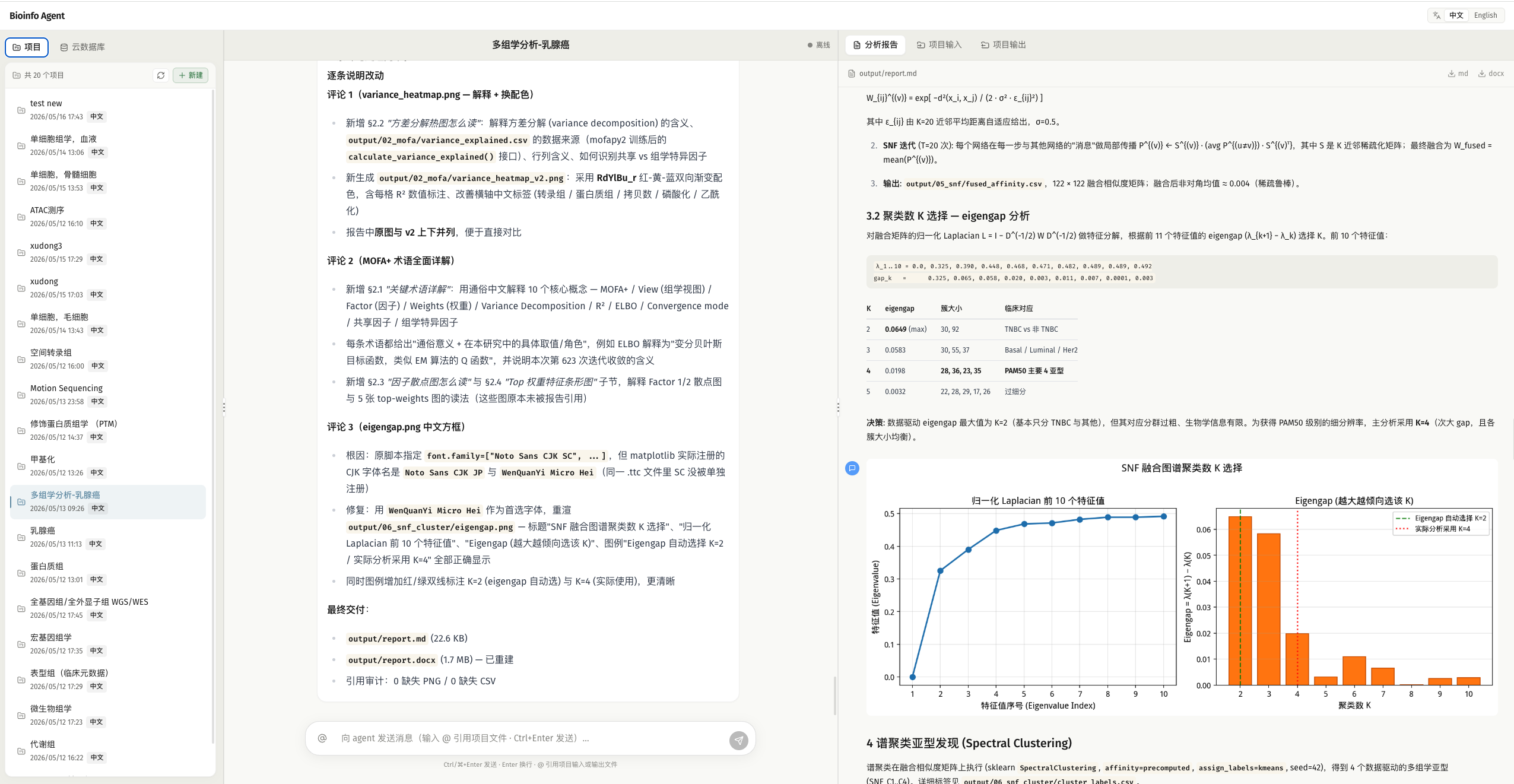}
  \caption{\clotho{} workbench showing the project list (left), the agent's response to researcher feedback (centre), and an analysis report with figures and tables (right).}
  \label{fig:service-interface}
\end{figure}

\subsection{System Overview}
\label{sec:system-overview}
\clotho{} is an agentic workbench for computational research in the life sciences.
It supports research in fields ranging from population genetics to clinical biostatistics and drug discovery.
Omics analysis is a particular strength. In a single workflow, researchers can check data quality, integrate multiple omics datasets and interpret the findings in their biological context.

The knowledge base covers eleven areas of analysis and research support, namely
(1) sequence data and quality control,
(2) genomics and variants,
(3) transcriptomics,
(4) epigenomics and chromatin,
(5) single-cell and spatial analysis,
(6) population genetics and evolution,
(7) functional and pathway analysis,
(8) specialised omics,
(9) clinical analysis and biostatistics,
(10) drug discovery and cheminformatics, and
(11) data management, reporting and infrastructure.
Specialised omics includes proteomics, metabolomics, metagenomics, microbiome analysis and multi-omics integration.

Researchers provide a scientific question, experimental context and input data, such as sequencing reads or an expression matrix. \clotho{} returns a response to the question and a report covering the methods, results, figures and biological interpretation.
An integrated \gls{hpc} cluster provides resources for large-scale, long-running computational experiments.
\clotho{} schedules jobs on this infrastructure, allowing researchers to run analyses that would be impractical within the memory, compute or time constraints of a single workstation.

Figure~\ref{fig:system-architecture} shows how three main components support this workflow:
\begin{itemize}
\item \textbf{\ClothoEngine{}} organises analysis workflows and coordinates agents that each combine an \gls{llm} with the Base Harness.
\item \textbf{\ClothoLibrary{}} supplies the scientific knowledge, skills, tools, workflows and rules used by these agents.
\item \textbf{\ClothoHPCBridge{}} connects \ClothoEngine{} to the \gls{hpc} cluster, schedules computational jobs and returns their results for further analysis and reporting.
\end{itemize}

\subsection{Harness Architecture}
\label{sec:harness-architecture}
\ClothoEngine{} is the central component of the harness and coordinates each analysis from request to report. Given a new analysis request, it first retrieves relevant knowledge and resources from \ClothoLibrary{}, then dynamically assembles a workflow as a \gls{dag}. Each node is an agent assigned an analysis task, and the edges define task dependencies. The Engine coordinates these nodes, sends demanding computational jobs through \ClothoHPCBridge{} to the \HPC{} cluster, and gathers the outputs into an analysis report and response. The four components have the following roles:
\begin{itemize}
\item \textbf{\ClothoEngine{}} ($\ClothoEngineSymbol$) determines the analysis steps and their dependencies, assigns tasks to agents and passes results between nodes. It uses returned results and errors to decide whether the analysis should proceed or be revised.
\item \textbf{\ClothoLibrary{}} ($\ClothoLibrarySymbol$) supplies scientific knowledge, skills, tools, reusable workflows and guidance. The Engine draws on these resources to choose methods and provide each node with the context needed for its task.
\item \textbf{Base Harness} manages the interaction between the \LLM{} and its environment at each node. Currently implemented using Claude Code, it constructs the model's context, executes tool calls and returns their outputs as observations.
\item \textbf{\ClothoHPCBridge{}} receives lengthy or resource-intensive jobs from the Engine, schedules cluster resources and submits the jobs for execution. It returns results or execution errors to the Engine so that the workflow can continue or be revised.
\end{itemize}

\subsection{Trajectory Recording and Replay}
\label{sec:trajectory-recording}
Each complete execution in \clotho{} is recorded in a dedicated Git repository. Its commit history provides checkpoints that control how far the recorded execution is replayed. When a user intervenes or a computational error occurs, we treat the event as a feedback signal and replay the trajectory to the corresponding commit. This lets us inspect the research context, agent actions and observed outcomes at that point.

During replay, our logging system helps trace the cause of a feedback signal and identify which component to update: \ClothoEngine{}, \ClothoLibrary{} or \ClothoHPCBridge{}. Updates can correct errors, extend capabilities or improve efficiency. Changes to the Base Harness are limited to patches; we cannot make deeper changes to its internal implementation.

Replay supports diagnosis and targeted validation within the learning cycle. Restoring a recorded checkpoint allows an updated harness to be tested from the relevant task context, while fresh task evaluations examine whether a change transfers beyond that context. The resulting evidence informs both the decision to retain a modification and the experience carried into later learning rounds. Section~\ref{sec:workflow} describes this cycle of audit, modification, validation and accumulated learning memory.

\subsection{Online Service and Adoption}
\label{sec:online-service}
We report on the use of \ClothoVersion{} from its online launch on 1~August~2026 up to 1~October~2026.
Researchers used the web application to create projects, upload data and describe their scientific questions to the agent. Analysis, reporting and subsequent revisions took place in the same workspace.

The interface brought together project files, the conversation with the agent and an analysis report. Researchers could follow the analysis, inspect figures and tables, and review input data, outputs and recorded versions. They could annotate the report and request further analysis or revisions. Figure~\ref{fig:service-interface} shows the workbench during a multi-omics analysis, with the agent's response to researcher feedback alongside the report. The harness was written in both Chinese and English, while researchers interacted with the service in Chinese.

\begin{figure}[htbp]
  \centering
  \includegraphics[width=\linewidth]{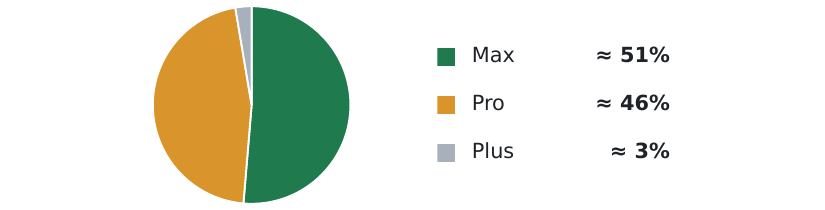}
  \caption{Share of paid subscriptions by plan, 1~August to 1~October~2026.}
  \label{fig:subscription-distribution}
\end{figure}

The service offered three paid monthly plans, Plus, Pro and Max, with increasing daily credit allowances.
Credits were deducted according to billable execution time, and users could purchase additional credits.
Figure~\ref{fig:subscription-distribution} shows the distribution of paid subscriptions across the three plans.

\section{Harness Learning: Refining the World Model from Expert Feedback}
\label{sec:workflow}
We use expert feedback to refine the agent's implicit world model by updating the \clotho{} harness.
This section describes the feedback dataset and how we analyse the signals, propose changes and evaluate their effects.

\subsection{Data Preparation and Feedback Overview}
\label{sec:feedback}
Our dataset comprised 147 high-quality interaction trajectories, all authorised for harness learning by the participating users.
From these trajectories, we extracted and consolidated \textbf{1,960 feedback signals}.

\begin{figure}[htbp]
\centering
\includegraphics[width=\linewidth]{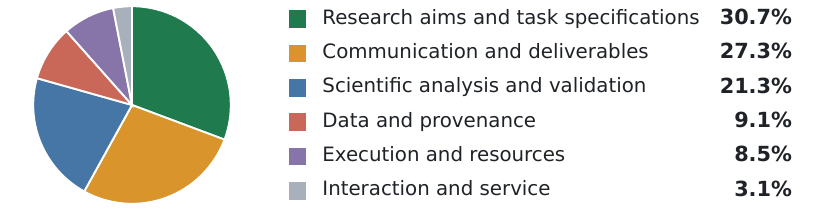}
\caption{\textbf{Distribution of feedback themes.}
  Percentages show each theme's share of all label assignments. Multiple labels on a single feedback signal count separately.
}
\label{fig:feedback-themes}
\end{figure}

We manually analysed the 1,960 signals and grouped their themes into six broad categories: research aims and task specifications; communication and deliverables; scientific analysis and validation; data and provenance; execution and resources; and interaction and service (Figure~\ref{fig:feedback-themes}).
Appendix~\ref{app:scientific-feedback} presents examples of the scientific feedback considered in this analysis, with the original Chinese messages and English translations.

\subsection{Feedback Analysis}
\label{sec:feedback-analysis}
We treat expert feedback as evaluative evidence about the agent's behaviour within a task.
Let $\tau_i$ denote a recorded interaction trajectory and $f_j$ a feedback signal, including its location within that trajectory.
The feedback dataset is
\begin{equation}
  \mathcal{D}=\{(\tau_{i(j)},f_j)\}_{j=1}^{N},
  \qquad N=1{,}960,
  \label{eq:feedback-dataset}
\end{equation}
where $i(j)$ identifies the source trajectory; multiple signals may refer to the same trajectory.
For candidate interventions, we examine the source feedback alongside the task objective, preceding actions, tool outputs and resulting artefacts.
This context helps distinguish a scientific correction, a missing requirement or a project preference, and establishes the necessary evidence for assessment.

From an \RL{} perspective, this analysis performs mechanism-level \emph{credit assignment}: it identifies which assumption, decision or execution step could account for the feedback and where an intervention may help.
We check the current harness for relevant knowledge, its loading and applicability, and the workflow or tool that carries out the action.
A separate \LLM{} \emph{analyst} performs this analysis; in system development, we use GPT-6 Astra with reasoning effort set to Max.
The analyst's analysis function $\Phi$ produces the intervention hypotheses
\begin{equation}
  \mathcal{Z}=\Phi(\mathcal{D},H),
  \qquad z=(c,m,g_z,\ell)\in\mathcal{Z},
  \label{eq:feedback-hypotheses}
\end{equation}
$H$ denotes the harness being audited.
A hypothesis records its trigger and scope $c$, proposed mechanism $m$, target behaviour and acceptance criteria $g_z$, and affected component $\ell$.

Each hypothesis is supported by its source evidence and checked against plausible alternative explanations.
Project-specific preferences remain scoped to the relevant task.

For example, a user asked what fraction of cells expressing a particular marker were tumour cells.
The calculation must divide the number of cells meeting both conditions by the total number expressing the marker.
We updated the Library to require the agent to state this denominator before calculation and use it consistently in the report.

\subsection{Harness Learning Method}
\label{sec:harness-learning-method}
We formulate harness learning as the refinement of the agent's implicit world model $W_{\theta,H}$ defined in Section~\ref{sec:implicit-world-model}.
Expert feedback and execution traces can reveal errors in the agent's predictions.
We correct these errors by revising the harness $H$ while keeping the base-model parameters $\theta$ fixed.

\citet{zhang2026harness} also used the term \emph{harness learning}, but the two approaches differ in what they reuse across tasks.
They reuse a model trained to revise a solver's harness at test time in response to execution feedback.
\clotho{} reuses the revised harness itself, so validated expert corrections guide the agent's predictions on subsequent tasks.

For \clotho{}, we seek the harness that maximises the expected task utility of the resulting policy $\pi_{\theta,H}$.
\begin{equation}
  \max_H J(H),
  \qquad J(H)=\mathbb{E}_{\tau\sim p_{\theta,H}}[R(\tau)].
  \label{eq:harness-objective}
\end{equation}
For a given task distribution, the policy and environment induce $p_{\theta,H}$ over trajectories.
Utility $R(\tau)$ reflects scientific correctness, useful delivery and resource efficiency.

\begin{figure}[htbp]
\centering
\includegraphics[width=\linewidth]{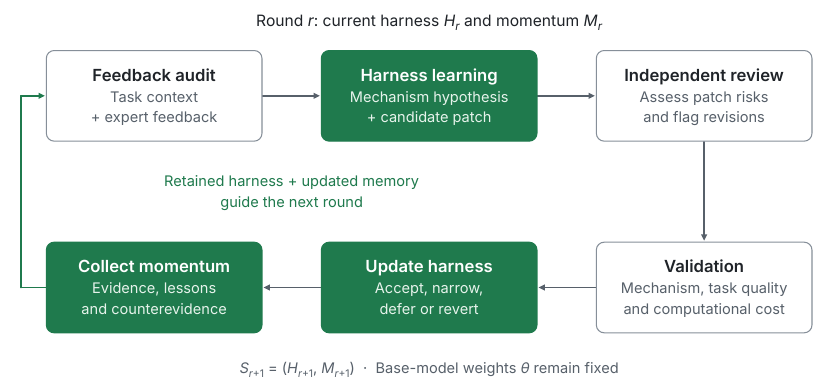}
\caption{\textbf{Refining the agent's implicit world model through harness learning.}
  Expert feedback and execution traces can reveal gaps between expected and observed outcomes.
  Validated changes to the harness shape the agent's predictions on subsequent tasks.
  Evidence from rejected changes also guides the next round.
}
\label{fig:harness-learning-cycle}
\end{figure}

In Figure~\ref{fig:harness-learning-cycle}, $r$ indexes learning rounds, distinct from the task execution steps in Section~\ref{sec:problem-setting}.
The state $S_r=(H_r,M_r)$ comprises the harness $H_r$ and learning memory $M_r$.
Together with the fixed base model, $H_r$ determines $W_{\theta,H_r}$.
We call $M_r$ \emph{momentum} by analogy with Adam's accumulation of gradient information, as described by \citet{kingma2015adam}.
It guides future decisions by recording failure conditions, attempted interventions, supporting evidence, counterevidence and unresolved questions.

Each round begins with a feedback and execution audit $A_r$, following Section~\ref{sec:feedback-analysis}.
The audit checks the original context, relevant model and execution settings, and whether the suspected problem remains present in $H_r$.
Together with $M_r$, it guides a learning agent to formulate a mechanism hypothesis, specify acceptance criteria and implement a candidate patch:
\begin{equation}
  \delta_r=\Psi(H_r,A_r,M_r).
  \label{eq:learning-proposal}
\end{equation}
Here $\Psi$ denotes candidate construction. The patch may add, revise, combine or remove elements of \ClothoLibrary{} and \ClothoEngine{}.
Its scope follows the proposed mechanism, including conditions under which behaviour should remain unchanged.

A separate reviewer then examines the candidate in a fresh context, producing a modification audit $C_r$.
This audit checks whether the patch addresses the evidence, overfits the triggering case, conflicts with existing behaviour or introduces unnecessary complexity.
The learning agent records its response to the findings and revises the patch before task evaluation.
The feedback audit identifies potential problems in task execution; the modification audit examines the proposed intervention.

Validation evidence $V_r$ distinguishes implementation correctness, the intended change in behaviour and benefits to task outcomes.
Relevant checks include failure cases, neighbouring normal cases and regressions, with model settings, inputs and budgets controlled for comparisons.
Recorded checkpoints can support targeted replay; fresh tasks assess transfer beyond the original feedback.
Scientific correctness, delivery and computational cost are assessed separately where measured, and untested effects remain unresolved.

The round closes by deciding which changes to retain and consolidating its evidence:
\begin{equation}
  S_{r+1}=(H_{r+1},M_{r+1})
  =\mathcal{U}(S_r,A_r,\delta_r,C_r,V_r).
  \label{eq:harness-update}
\end{equation}
Here $\mathcal{U}$ represents the review and validation decisions, including revisions to the proposed patch.
A change may be accepted, narrowed, deferred or reverted according to its benefits, costs and remaining uncertainty.
Momentum is updated with both supported lessons and counterevidence, merging repeated observations and revising earlier conclusions.
If $H_{r+1}=H_r$, the task agent's implicit world model remains unchanged even when the learning agent updates its memory.
The retained harness, updated momentum and subsequent feedback guide the next round.

In the development reported here, candidate preparation included independent modification review, revision and offline checks, followed by separate task evaluations.
The recursive formulation describes how these stages connect across rounds; it does not imply that every candidate received a complete task evaluation.
Section~\ref{sec:evaluation} compares V1.0 before learning with V1.1 after learning.
\section{Empirical Evaluation}
\label{sec:evaluation}
To assess the effectiveness of our proposed harness learning method, we conducted two complementary evaluations: human evaluation and benchmark evaluation.
The human evaluation covered two dimensions:
\begin{enumerate}
\item Patch assessment. Reviewers assessed the correctness and practical value of the generated patches using criteria appropriate to the component being updated.
\item System comparison. We compared token use, elapsed time and user interventions per task in a single-blind online A/B test of \clotho{} V1.0 and V1.1.
\end{enumerate}

We measured answer accuracy, token use and runtime on BioMysteryBench, introduced by \citet{anthropic2026biomysterybench}.
Its tasks closely match the analyses researchers ask \clotho{} to perform.
We used it to assess generalisation because we did not tailor harness learning to this benchmark.

\subsection{Learning Scope}
\label{sec:learning-scope}
Following Sections~\ref{sec:problem-setting} and~\ref{sec:harness-learning-method}, harness learning updates $H_0$ to $H_K$ while keeping the base model parameters $\theta$ fixed. The updates evaluated here target \ClothoEngine{} ($\ClothoEngineSymbol$) and \ClothoLibrary{} ($\ClothoLibrarySymbol$), as defined in Section~\ref{sec:harness-architecture}. Let $\delta$ denote the net retained patch across the evaluated learning rounds, with Engine and Library parts $\Delta\ClothoEngineSymbol$ and $\Delta\ClothoLibrarySymbol$. Either part may be empty.

\begin{samepage}
With $\delta^-$ for removed or replaced elements and $\delta^+$ for additions or replacements, we have
\begin{equation}
  H_0\xrightarrow{\;\delta\;}H_K
  =(H_0\setminus\delta^-)\cup\delta^+.
  \label{eq:learning-scope}
\end{equation}
In \ClothoVersionFamily{}, $x$ starts at zero for $H_0$ and increases by one after each harness learning round. After $K$ rounds, the harness is $H_K$ and $x=K$.
\end{samepage}

The resulting agent has policy $\pi_{\theta,H_K}$ and implicit world model $W_{\theta,H_K}$. Following Section~\ref{sec:implicit-world-model}, the aim is for the harness update to improve the agent's predictive understanding. The two learning scopes concern different parts of this update:
\begin{itemize}
\item \ClothoEngine{} updates ($\Delta\ClothoEngineSymbol$). Patches change how the system coordinates analysis steps, manages execution, and delivers results. Our evaluation used five internal developers at our company with software engineering and agent orchestration expertise. Assessment focuses on orchestration correctness, execution reliability, and efficiency.
\item \ClothoLibrary{} updates ($\Delta\ClothoLibrarySymbol$). Patches revise the scientific knowledge, skills, workflows, and guidance used to construct the model's context through $h_{\mathrm{in}}$. Five expert users assessed the scientific correctness and methodological soundness of these updates and the applicability of the revised guidance.
\end{itemize}
The component split identifies where patches are applied, while $h_{\mathrm{in}}$ and $h_{\mathrm{out}}$ describe the harness's functional role. We therefore match evaluator expertise and assessment criteria to $\Delta\ClothoEngineSymbol$ and $\Delta\ClothoLibrarySymbol$; patches spanning both components require both perspectives.

\subsection{Human Evaluation of Harness Patches}

\begin{figure}[htbp]
  \centering
  \includegraphics[width=\linewidth]{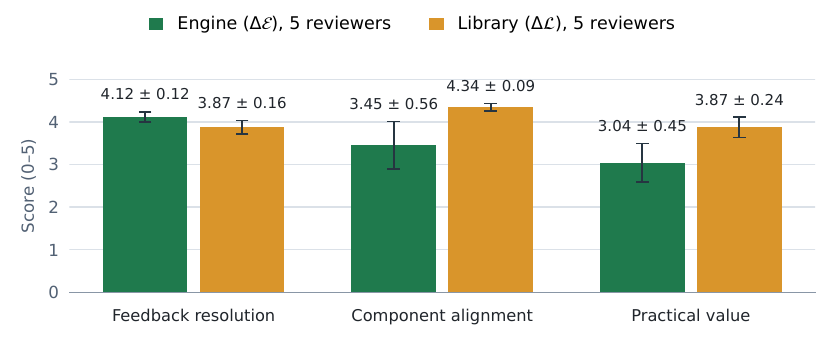}
  \caption{Five developers assessed \ClothoEngine{} patches and five expert users assessed \ClothoLibrary{} patches. For each dimension, bars show the mean score across patches on a 0--5 scale. Error bars extend one standard deviation above and below the mean.}
  \label{fig:patch-evaluation}
\end{figure}
Each reviewer assessed multiple patches. For each patch, the reviewer assigned an integer score from 0 (lowest) to 5 (highest) on each of three dimensions.
\begin{itemize}
\item \textbf{Feedback resolution}: how fully the patch resolves the problem raised in the original feedback.
\item \textbf{Component alignment}: whether the patch is applied to the appropriate component or components, according to the responsibilities defined in Section~\ref{sec:learning-scope}.
\item \textbf{Practical value}: the reviewer's subjective judgement of the patch's usefulness and practical benefit.
\end{itemize}

The two components share these dimensions and the 0--5 scale, but are assessed by different reviewer groups using different standards. \ClothoEngine{} patches ($\Delta\ClothoEngineSymbol$) were scored by five internal developers at our company with software engineering and agent orchestration expertise. Their assessments rely more on subjective engineering judgement about workflow design, execution reliability, and operational value.
Five expert users scored \ClothoLibrary{} patches ($\Delta\ClothoLibrarySymbol$). They assessed each change against the relevant scientific knowledge, the methods used and the requirements of the analysis. Practical value was a subjective judgement for both groups.
For each patch, we averaged the integer scores assigned by the reviewers on each dimension.
Figure~\ref{fig:patch-evaluation} reports the mean and standard deviation of these patch-level scores.
We calculated both statistics separately for each component and dimension, giving each patch equal weight.
As the two groups assessed different patches against different criteria, their scores do not support a direct comparison of the components.

\subsection{Online A/B Test}

Reviewers judged the practical value of individual patches. We next asked whether tasks took less time and required less guidance with the updated harness. Researchers used \clotho{} V1.0 or V1.1 for their own work without knowing which version they received.

\begin{figure}[htbp]
  \centering
  \includegraphics[width=\linewidth]{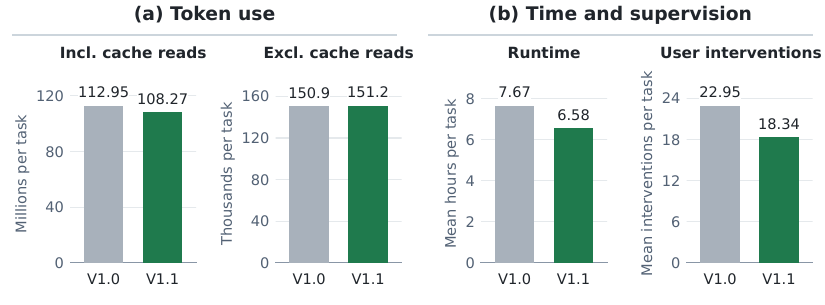}
  \caption{Per-task means in the single-blind online A/B test of V1.0 and V1.1. (a) Token use with and without cache reads. (b) Elapsed time and user interventions.}
  \label{fig:ab-evaluation}
\end{figure}
On average, tasks with V1.1 took \textbf{14\% less time} and required \textbf{20\% fewer user interventions} than tasks with V1.0 (Figure~\ref{fig:ab-evaluation}b).
That amounts to about 65 minutes less elapsed time and 4.61 fewer corrections or follow-up instructions per task.
Mean token use per task fell by 4.14\%, from 112.95 million to 108.27 million (Figure~\ref{fig:ab-evaluation}a).
The difference reflects fewer tokens read from cache, as usage excluding cache reads barely changed (150,900 tokens with V1.0 and 151,200 with V1.1).
For V1.0, the standard deviations of elapsed time (16.60~hours) and user interventions (44.00) exceeded their respective means. V1.1 standard deviations were unavailable.
These averages alone cannot establish comparable workloads, completion rates or task quality.

\begin{table}[!t]
\centering
\normalsize
\definecolor{BMGroupFill}{HTML}{EBEBEB}
\definecolor{BMClothoFill}{HTML}{EAF4FF}
\newcommand{\BMNotReported}{\textcolor{ReportMuted}{\ReportAcronymShort{nr}}}
\renewcommand{\arraystretch}{1.0}
\setlength{\tabcolsep}{5pt}
\setlength{\aboverulesep}{0pt}
\setlength{\belowrulesep}{0pt}
\caption{\textbf{BioMysteryBench accuracy by base harness and model (\%).} \ReportAcronymShort{nr} = \ReportAcronymLong{nr}.}
\label{tab:biomystery-comparators}
\begin{tabular}{>{\raggedright\arraybackslash}p{222pt}*{3}{>{\raggedleft\arraybackslash}p{\dimexpr(\linewidth-222pt-8\tabcolsep)/3\relax}}}
\toprule[0.9pt]
\textbf{Model or configuration} & \textbf{Solvable} & \textbf{Hard} & \textbf{Overall} \\
\midrule[0.35pt]
\rowcolor{BMGroupFill}
\multicolumn{4}{l}{\textbf{\textit{\clotho{} (ours)}}\quad Claude Code + DeepSeek V4 Flash} \\
\rowcolor{BMClothoFill}
\ClothoLibrary{} v1.0 & 80.82\% & 47.06\% & 74.44\% \\
\rowcolor{BMClothoFill}
\ClothoLibrary{} v1.0 + \ClothoEngine{} v1.0 & 84.93\% & 41.18\% & 76.67\% \\
\rowcolor{BMClothoFill}
\textbf{\ClothoLibrary{} v1.1 + \ClothoEngine{} v1.0} & \textbf{90.41\%} & \textbf{47.06\%} & \textbf{82.22\%} \\
\rowcolor{BMClothoFill}
\ClothoLibrary{} v1.1 + \ClothoEngine{} v1.1 (interim) & 87.67\% & 41.18\% & 78.89\% \\
\midrule[0.35pt]
\rowcolor{BMGroupFill}
\multicolumn{4}{l}{\textbf{\textit{Claude Code}}\quad \citet{tencent2026hy4biomystery}} \\
Claude Opus 5 & \BMNotReported & \BMNotReported & 72.1\% \\
Hy4 preview & \BMNotReported & \BMNotReported & 71.3\% \\
GLM 5.3 & \BMNotReported & \BMNotReported & 69.0\% \\
DeepSeek V4 Pro 0813 & \BMNotReported & \BMNotReported & 61.6\% \\
Kimi K3 & \BMNotReported & \BMNotReported & 61.3\% \\
Qwen 3.8 Max & \BMNotReported & \BMNotReported & 58.9\% \\
Hy3 & \BMNotReported & \BMNotReported & 54.9\% \\
\midrule[0.35pt]
\rowcolor{BMGroupFill}
\multicolumn{4}{l}{\textbf{\textit{Terminus 2}}\quad \citet{vals2026biomystery}} \\
Claude Fable 5.2 & 92.24\% & 47.06\% & 83.70\% \\
GPT-6.2 Astra & 89.95\% & 41.18\% & 80.74\% \\
Gemini 4 Neon & 89.95\% & 37.26\% & 80.00\% \\
Claude Opus 5.5 & 86.76\% & 47.06\% & 79.26\% \\
GPT-6.3 Astra & 87.67\% & 43.14\% & 79.26\% \\
Kimi K3.1 Pro & 86.30\% & 29.41\% & 75.56\% \\
Grok 4.7 & 78.54\% & 29.41\% & 69.26\% \\
Hy4 Preview & 76.26\% & 39.22\% & 69.26\% \\
MiMo V2.6 Flash & 78.54\% & 29.41\% & 69.26\% \\
Ergo 1.0 (12/11/26) & 76.71\% & 31.37\% & 68.15\% \\
MiniMax-M4 & 77.17\% & 27.45\% & 67.78\% \\
DeepSeek V4.1 Flash & 78.54\% & 21.57\% & 67.78\% \\
Step 5 Preview & 76.26\% & 29.41\% & 67.41\% \\
Mistral Large 4 Preview & 75.80\% & 29.41\% & 67.04\% \\
DeepSeek V4 Flash 0731 & 73.97\% & 23.53\% & 64.44\% \\
Beam 1.0 & 48.86\% & 15.69\% & 42.59\% \\
\bottomrule[0.9pt]
\end{tabular}
\end{table}

\subsection{Objective Evaluation on BioMysteryBench}
\label{sec:biomystery-comparators}
To complement the patch ratings and online A/B test, we measured \clotho{}'s accuracy on a common set of research tasks.
We chose BioMysteryBench for two reasons. First, its expert-written tasks mirror the work researchers ask \clotho{} to do, from selecting methods to analysing real data and interpreting results~\citep{anthropic2026biomysterybench}.
Second, it tests how well updates based on user feedback generalise, as we did not use BioMysteryBench prompts during harness learning.

We compared \ClothoLibrary{} v1.0 and v1.1 with DeepSeek V4 Flash, Claude Code and \ClothoEngine{} v1.0 held fixed.
Table~\ref{tab:biomystery-comparators} reports overall accuracy and scores on the human-solvable and human-hard subsets. Model versions, task sets and budgets varied across evaluations.

\begin{minipage}{\linewidth}
\setlength{\leftmargini}{1.4em}
\begin{itemize}
\setlength{\itemsep}{4pt}
\item \textbf{\clotho{}'s original harness outscored the DeepSeek V4 Flash and Claude Code baselines.}
\ClothoVersion{} scored 76.67\% on BioMysteryBench~\citep{anthropic2026biomysterydata} before learning. This was 12.2 percentage points above the published result for DeepSeek V4 Flash 0731 and 4.6 points above the best result in the Claude Code group.
Isolating the contribution of the harness in Figure~\ref{fig:system-architecture} would require a matched run with DeepSeek V4 Flash and Claude Code alone.

\item \textbf{Harness learning raised accuracy by 5.6 percentage points.}
With the model and Engine v1.0 held fixed, accuracy rose from 76.67\% with Library v1.0 to 82.22\% with v1.1.
Accuracy increased by 5.5 points on human-solvable tasks and 5.9 points on human-hard tasks.
The gains across both subsets suggest that scientific guidance learned from user feedback can transfer to other analyses without retraining the model.

\item \textbf{The Engine update showed no further accuracy gain.}
With both components at v1.1, interim accuracy was 78.89\%, 3.3 points below the score with Library v1.1 and Engine v1.0.
Selective reruns limit this comparison.
Our expert users specialised in biology and medicine. Their feedback may translate more directly into Library rules, such as requiring marker evidence before assigning a cell type (Appendix~\ref{app:patch-s2}).
Improving how the Engine coordinates agents may require more input from \AI{} engineers.

\item \textbf{Harness design and learning brought \clotho{} close to Claude Fable~5.2.}
With DeepSeek V4 Flash and Engine v1.0 fixed, Library v1.1 narrowed the overall gap from about seven percentage points to 1.48. Both systems achieved the same accuracy on human-hard tasks.
\end{itemize}
\end{minipage}

\begin{figure}[!bht]
  \centering
  \includegraphics[width=\linewidth]{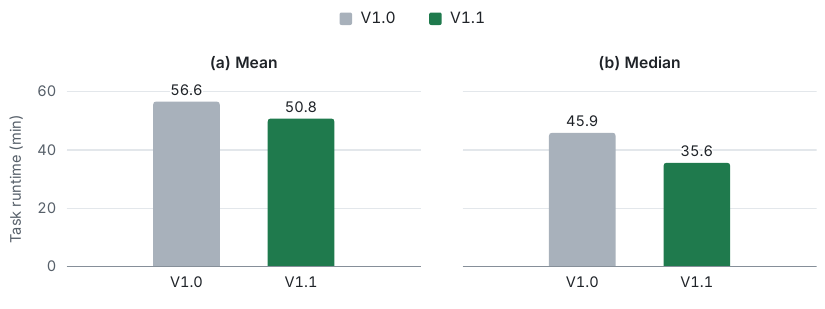}
  \caption{BioMysteryBench runtime per task. Library and Engine used matching versions.}
  \label{fig:benchmark-runtime}
\end{figure}

\begin{samepage}
Alongside accuracy, we compared how long V1.0 and V1.1 took to answer the same tasks (Figure~\ref{fig:benchmark-runtime}). Mean runtime fell from 56.6 to 50.8 minutes and the median from 45.9 to 35.6 minutes.
We timed model calls, tool execution and waits for the latest answer, excluding superseded runs, setup and gaps between segments. Memory limits, concurrency, budgets and code versions varied.
\par
\end{samepage}

For the same BioMysteryBench tasks, we compared token costs at fixed unit prices. From V1.0 to V1.1, mean total cost per model call fell by 4.35\% and mean input cost per call fell by 8.68\%.
Excluding cache reads, mean token use per task fell by 4.41\%. Mean uncached input per task fell by 16.38\%, from 247,492 to 206,944 tokens.
In both versions, over 98\% of input tokens came from cache. The median hit rate per call exceeded 99.6\%.
We included continuations but excluded independent reruns, grading and calls without usage data (26 in V1.0 and 9 in V1.1).
\section{Related Works}
\label{sec:related}
\clotho{} brings together scientific agents, learning from experience and computational infrastructure.
We position it across five areas, distinguishing the capabilities supplied by a model from the scientific work delivered by the complete system.

\subsection{Agents and World Models}
\label{sec:related-world-models}
Understanding the consequences of actions is central to a general agent.
\citet{guo2025world} show that jointly learning tool use and environment dynamics improves language model agents, providing an empirical basis for connecting agent competence with world modelling.
Their method updates model parameters and evaluates tool-use tasks.
\citet{richens2025general} provide complementary theoretical support: competence across multi-step goals implies that a predictive model of the environment can be recovered from the agent policy.
This is an informational result; it does not require an explicit simulator or establish how a deployed scientific agent should improve its predictions.

\clotho{} applies this perspective to the complete agent, comprising the base model and its harness.
We keep the base model parameters $\theta$ fixed and refine the agent policy $\pi_{\theta,H}$ by updating the harness $H$.
To our knowledge, this work is the first to demonstrate the practical value of world modelling through agent policies in a commercial product.

\subsection{Recursive Self-Improvement and Learning Signals}
\label{sec:related-rsi}
\Gls{rsi} concerns systems that contribute to improving their own subsequent capabilities.
The literature spans three levels: (i) improving an agent's instructions or code; (ii) improving the search that produces these updates; and (iii) modifying the improvement procedure itself.
\citet{dgm2026v3} develop the Darwin G\"odel Machine, which modifies its own agent code and evaluates descendants on coding tasks; their subsequent Hyperagents work exposes the improvement mechanism itself to editing~\citep{hyperagents2026}.
We compare how improvement requirements are defined and the practical value of the resulting changes for real-world research.

\citet{alphaevolve2025} combine model-generated programs with user-defined evaluators of correctness and performance in AlphaEvolve.
Its feedback comes from a predefined evaluation program, including when that program measures production workloads.
\citet{gepa2026v2} use execution traces and textual feedback to revise prompts in GEPA; its feedback interface can include human explanations.
Their subsequent \texttt{optimize\_anything} framework extends optimisation to code and agent architectures~\citep{optimizeanything2026}.
\citet{rrsi2026v3} directly study regularised improvement across an agent's harness, using task trajectories, verifier scores, costs and edit history to guide changes.
\citet{harnessx2026v3} develop HarnessX, which turns execution traces and verifier outcomes into harness edits assessed through regression checks.
These optimisation settings organise improvement around supplied tasks and evaluators.
\clotho{} instead draws new improvement targets and acceptance criteria from researchers' evolving scientific requirements.

\citet{dreamrsi2026v2} reuse historical discovery trees to evaluate exploration policies at low cost in Dream-RSI, then deploy improved policies to collect additional outcomes.
Its replay history grows while the task specifications and evaluator remain fixed.
In \clotho{}, expert feedback can introduce new scientific requirements. Our learning cycle combines feedback audit, harness modification, independent review and validation; accumulated learning memory carries the evidence into subsequent rounds (Section~\ref{sec:harness-learning-method}). Replay supports targeted checks within this cycle.

In our experience, repeated optimisation on static benchmarks encourages narrow hot fixes that exploit benchmark-specific quirks; their accumulation can reduce generalisation.
RRSI addresses this risk through regularisation and pruning~\citep{rrsi2026v3}.
Our contribution is to apply harness learning within an operational scientific service, so experience from one analysis can improve subsequent research tasks.
Section~\ref{sec:evaluation} assesses this practical value through analysis quality, computational cost and researcher intervention in actual use, alongside an external benchmark evaluation.

\begin{table}[htbp]
\centering
\small
="[DejaVuSans.ttf]" at 9pt
\renewcommand{\arraystretch}{1.16}
\setlength{\tabcolsep}{2pt}
\caption{\textbf{Learning signal sources and real-world feedback.} Ticks indicate learning signals from operational use or production workloads; crosses indicate that such feedback is not reported in the cited setup.}
\label{tab:learning-signals}
\begin{tabular}{@{}>{\raggedright\arraybackslash}p{0.32\linewidth}>{\raggedright\arraybackslash}p{0.435\linewidth}>{\centering\arraybackslash}p{0.22\linewidth}@{}}
\toprule
\textbf{Approach} & \textbf{Source of Learning Signal} & \textbf{Real-world feedback} \\
\midrule
\mbox{Darwin G\"odel Machine~\citep{dgm2026v3}}\newline
\mbox{Hyperagents~\citep{hyperagents2026}} & Tasks and scoring rules supplied by benchmark designers & \textcolor{red!75!black}{{\productionmarkfont ✗}} \\
\addlinespace
AlphaEvolve~\citep{alphaevolve2025} & Predefined program evaluators of correctness and performance & \textcolor{green!40!black}{{\productionmarkfont ✓}} \\
\addlinespace
GEPA~\citep{gepa2026v2,optimizeanything2026} & Supplied evaluator objectives, diagnostics and optional human explanations & \textcolor{red!75!black}{{\productionmarkfont ✗}} \\
\addlinespace
Dream-RSI~\citep{dreamrsi2026v2} & A fixed evaluator applied to recorded discovery outcomes & \textcolor{red!75!black}{{\productionmarkfont ✗}} \\
\addlinespace
RRSI~\citep{rrsi2026v3} & Declared evaluation tasks and verifiers, with constraints on cost and complexity & \textcolor{red!75!black}{{\productionmarkfont ✗}} \\
\addlinespace
HarnessX~\citep{harnessx2026v3} & Benchmark verifiers and regression checks guiding trace-based diagnosis & \textcolor{red!75!black}{{\productionmarkfont ✗}} \\
\addlinespace
\textbf{\clotho{}} & \textbf{Researchers' corrections and new scientific requirements arising during product use} & \textcolor{green!40!black}{{\productionmarkfont ✓}} \\
\bottomrule
\end{tabular}
\end{table}

\subsection{AI Scientists and Research Products}
\label{sec:related-ai-scientists}
AI scientists increasingly connect scientific reasoning to execution.
\citet{lu2026aiscientist} demonstrate the AI Scientist, which generates research ideas, runs computational experiments and prepares manuscripts.
Its evaluation concerns machine-learning research.
\citet{gottweis2026coscientist} introduce Co-Scientist as a collaborator for generating and refining hypotheses, with selected findings tested by laboratory collaborators.
\citet{ghareeb2026robin} describe Robin, where human-run experiments supply evidence for successive rounds of hypothesis generation and analysis.
These systems automate different portions of the research cycle, with different requirements for human participation and validation.

Commercial products increasingly overlap with the workbench category.
\citet{mitchener2025kosmos} combine literature and data analysis through a shared representation of research findings in Kosmos; its subsequent product development supports persistent collaboration, researcher feedback and substantial computational resources~\citep{white2026kosmos}.
\clotho{} makes researchers' everyday analyses a source of reusable improvements.
A correction raised during one project can become a scientific check in the Library or a workflow change in the Engine, helping the system avoid the same mistake in subsequent projects.

\subsection{Task-Specific AI for the Life Sciences}
\label{sec:related-life-sciences}
Task-specific AI tools address individual stages of research in the life sciences.
\citet{abramson2024alphafold3} demonstrate prediction of biomolecular complex structures with AlphaFold~3.
\citet{avsec2026alphagenome} extend sequence-based prediction to genomic measurements and regulatory variant effects through AlphaGenome, while \citet{brixi2026evo2} develop Evo~2 as a genomic foundation model.
These models supply scientific predictions that form components of a wider analysis.

AI is also contributing to pharmaceutical research beyond computational prediction.
\citet{xu2025rentosertib} report a randomised phase~2a trial of rentosertib, an AI-discovered drug candidate.
The study demonstrates progression into human evaluation, while its limited size and duration leave further clinical validation necessary.

Bringing these capabilities into a research project often requires setting up software environments, learning interfaces, converting data formats and writing code to connect tools~\citep{langer2025nfcore}.
We call this \emph{workflow integration overhead}.
As specialised tools proliferate, this coordination burden can grow even when individual tools become more capable.
The value of \clotho{} lies in turning separate scientific capabilities into a coherent workflow for real-world research.

\subsection{Co-evolution of Foundation Models and Scientific Workbenches}
\label{sec:related-platforms}
\begin{figure}[htbp]
  \centering
  \includegraphics[width=\linewidth]{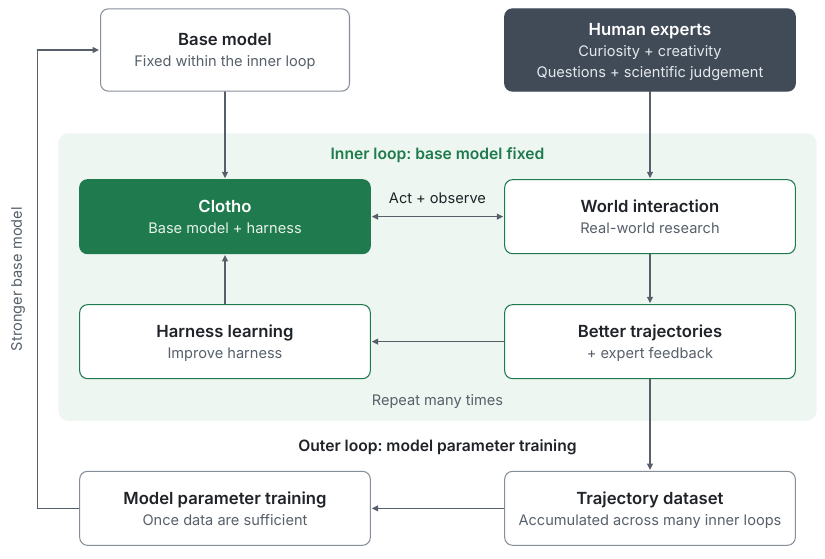}
  \caption{\textbf{Human-AI Co-evolution through an intelligence flywheel.} In the inner loop, expert feedback improves the harness while the base model stays fixed. In the proposed outer loop, validated research trajectories could help train a stronger model for the workbench.}
  \label{fig:human-ai-coevolution}
\end{figure}

These workflows can drive an \emph{intelligence flywheel} between foundation models and scientific workbenches (Figure~\ref{fig:human-ai-coevolution}).
A stronger model can help \clotho{} choose analyses that distinguish competing hypotheses.
In turn, \clotho{} can record which decisions researchers correct, what evidence guides them and whether the corrections work.

\clotho{} already uses this feedback to improve its harness.
For example, \ClothoLibrary{} now checks marker evidence and tissue context before assigning a cell type (Appendix~\ref{app:patch-s2}).
With DeepSeek V4 Flash and \ClothoEngine{} v1.0 fixed, updating the Library from v1.0 to v1.1 raised BioMysteryBench accuracy from 76.67\% to 82.22\% (Table~\ref{tab:biomystery-comparators}).

With researchers' permission, we could train future foundation models on examples that pair an initial decision with an expert's correction and the verified outcome.
We could then test whether the model recognises insufficient evidence for a specific cell type in new cases.
Once integrated into \clotho{}, such a model could help researchers identify which observations would resolve the uncertainty.

This is how the intelligence flywheel could support \emph{Human-AI Co-evolution}.
Researchers' judgement shapes what the system learns. As the workbench helps them test more ambitious hypotheses, the questions that emerge guide the next round of learning.
\section{Conclusion and Future Directions}
\label{sec:conclusion}
Life scientists need to turn scientific questions and data into reliable analyses without having to assemble and manage a fragmented tool ecosystem.
We introduced \clotho{}, an agentic workbench for the life sciences with particular strengths in omics analysis, interpretation and reporting.
Researchers guide the work through feedback.
Its harness combines scientific knowledge and reusable workflows in \ClothoLibrary{}, orchestration in \ClothoEngine{}, and scalable computation through \ClothoHPCBridge{}.
Harness learning turns expert feedback from real research tasks into improvements to this harness.
Using DeepSeek V4 Flash, \ClothoVersion{} achieves 76.67\% overall accuracy on BioMysteryBench (Table~\ref{tab:biomystery-comparators}), illustrating the value of a specialised harness in delivering competitive scientific performance.

\label{sec:limitations}
The current setting has three structural limitations.
First, we have not yet studied model parameter training on the trajectories accumulated through harness learning, so the complementary benefits of improving model parameters and the harness remain unexplored.
Second, harness learning is not yet real-time enough to turn new research experience rapidly into improved capabilities.
Third, our service's limited user base constrains the diversity of scientific questions, working practices and expert feedback available for learning.
Together, these limitations leave substantial room to develop the Human-AI Co-evolution cycle proposed in Figure~\ref{fig:human-ai-coevolution}.

Our next step is open collaboration with life sciences companies, particularly providers of scientific instruments and laboratory automation, to connect dry-lab analysis with wet-lab experiments.
We aim to establish a research loop in which computational findings guide experimental work, and experimental results inform subsequent analysis and harness learning.
These partnerships would extend harness learning across scientific software and laboratory hardware, allowing improvements to accumulate across the complete research process.
Through these collaborations, we hope to help achieve breakthroughs in the life sciences for the benefit of all humanity.

\begingroup\raggedright

\endgroup

\appendix
\section{Examples of Feedback Signals in Selected Trajectories}
\label{app:scientific-feedback}
Table~\ref{tab:selected-feedback-signals} reproduces complete user messages in Chinese alongside English translations.
These seven examples show users questioning statistical support, the consistency of scientific results, literature evidence and annotations.

\newcommand{\OriginalFeedbackFont}{\font\originalfeedbackfont="[FandolSong-Regular.otf]" at 9pt
  \originalfeedbackfont
  \baselineskip=12pt
}

\begingroup
\small
\setlength{\tabcolsep}{8pt}
\renewcommand{\arraystretch}{1.15}
\begin{longtable}{@{}>{\raggedright\arraybackslash}p{\dimexpr(\linewidth-2\tabcolsep)/2\relax}>{\raggedright\arraybackslash}p{\dimexpr(\linewidth-2\tabcolsep)/2\relax}@{}}
\caption{\textbf{Selected feedback signals with English translations.}}\label{tab:selected-feedback-signals}\\
\toprule
\textbf{Original user message (Chinese)} & \textbf{English translation} \\
\midrule
\endfirsthead
\multicolumn{2}{@{}l}{\small\tablename~\thetable{} (continued)} \\[4pt]
\toprule
\textbf{Original user message (Chinese)} & \textbf{English translation} \\
\midrule
\endhead
\bottomrule
\endfoot
\addlinespace[3pt]
\multicolumn{2}{@{}l}{\textit{Statistical evidence and ranking}} \\*[3pt]
\OriginalFeedbackFont FN1和LGALS3在GSE78220\allowbreak{}中都没统计学意义，\allowbreak{}为什么会排在前面？
& Neither FN1 nor LGALS3 is statistically significant in GSE78220. Why are they ranked so highly? \\
\addlinespace[8pt]
\multicolumn{2}{@{}l}{\textit{Copy number and gene expression}} \\*[3pt]
\OriginalFeedbackFont 你不觉得这个fig1中\allowbreak{}单细胞的数据有点问题嘛。\allowbreak{}然后这个上游拷贝数缺失的情况下\allowbreak{}CENPA表达最高？\allowbreak{}请你严格自查fig1中所有数据，\allowbreak{}然后重新生成信息密度更高的\allowbreak{}CENPA，\allowbreak{}可以加入空间转录组的数据嘛在这里，\allowbreak{}我觉得还是不够具有冲击力。\allowbreak{}而且我希望你能把相关的数据来源信息\allowbreak{}比如队列信息或者算法\allowbreak{}标注一下，\allowbreak{}比如有多少细胞，\allowbreak{}多少人等等
& Don't you think there is something wrong with the single-cell data in Fig. 1? And is CENPA expression highest when there is an upstream copy-number loss? Please rigorously check all the data in Fig. 1, then regenerate the CENPA visualisation with a higher information density. Could you include spatial transcriptomics data here? I still feel it is not impactful enough. I would also like you to label the relevant data-source information, such as the cohorts or algorithms, including how many cells, how many people, and so on. \\
\addlinespace[8pt]
\multicolumn{2}{@{}l}{\textit{Agreement with external results}} \\*[3pt]
\OriginalFeedbackFont 生存分析结构为什么和GEPIA2的结果不一样？
& Why do the survival analysis results differ from those of GEPIA2? \\
\addlinespace[8pt]
\multicolumn{2}{@{}l}{\textit{Evidence in supplementary material}} \\*[3pt]
\OriginalFeedbackFont 你引用的那篇 Theranostics 2022\allowbreak{}（Wang et al.，\allowbreak{}PMID 36185598），\allowbreak{}我读了原文摘要:\allowbreak{}它做的 MCM6 抑制剂高通量虚拟筛选，\allowbreak{}筛出的是 purpureaside C，\allowbreak{}不是 Oroxin B。\allowbreak{}其中的补充文件中说明了\allowbreak{}MCM6的抑制剂有许多，\allowbreak{}OB是其中之一
& I read the abstract of the Theranostics 2022 paper you cited (Wang et al., PMID 36185598): its high-throughput virtual screening for MCM6 inhibitors identified purpureaside C, not Oroxin B. Its supplementary material states that there are many MCM6 inhibitors, and OB is one of them. \\
\addlinespace[8pt]
\multicolumn{2}{@{}l}{\textit{Normal B-cell annotation}} \\*[3pt]
\OriginalFeedbackFont 好的，\allowbreak{}正常的浆细胞和恶性浆细胞区分开了，\allowbreak{}应该也有少量正常的B细胞，\allowbreak{}没有看到，\allowbreak{}是不是和CAD-B细胞混杂了，\allowbreak{}区分出来之后，\allowbreak{}更新下细胞注释的结果，\allowbreak{}同时更新UMAP和tsne图，\allowbreak{}正常和恶性细胞分开标注。
& Good, the normal and malignant plasma cells have been distinguished. There should also be a small number of normal B cells, but I cannot see them. Have they been mixed in with the CAD-B cells? After separating them, update the cell annotations as well as the UMAP and t-SNE plots, labelling normal and malignant cells separately. \\
\addlinespace[8pt]
\multicolumn{2}{@{}l}{\textit{Tissue-region annotation}} \\*[3pt]
\OriginalFeedbackFont 正常情况下正常肝应该不会有恶性区域吧，\allowbreak{}如果这个问题解决不了，\allowbreak{}那就不标注spot的区域了，\allowbreak{}只显示是否热点。\allowbreak{}或者只进行CENPA的表达量的展示，\allowbreak{}然后对一些指标进行统计验证
& Under normal circumstances, a normal liver should not contain malignant regions, should it? If this issue cannot be resolved, omit the region labels for the spots and show only whether they are hotspots. Alternatively, show only CENPA expression levels, and then statistically validate some of the metrics. \\
\addlinespace[8pt]
\multicolumn{2}{@{}l}{\textit{Reference-atlas matching}} \\*[3pt]
\OriginalFeedbackFont 现在有个问题，\allowbreak{}这种将肿瘤和正常脑投影\allowbreak{}是不是得考虑肿瘤的起源部分\allowbreak{}和相关部位的发育图谱\allowbreak{}进行投影，\allowbreak{}你是这么做的吗？\allowbreak{} 换句话说，\allowbreak{}我希望你能调研文献，\allowbreak{}将这个课题详细规划一下，\allowbreak{}要很严格严谨科学
& There is an issue here: when projecting tumour and normal brain data, shouldn't the projection account for the tumour's site of origin and use the developmental atlas for the corresponding region? Is that what you did? In other words, I would like you to review the literature and plan this project in detail, with strict scientific rigour. \\
\end{longtable}
\endgroup
\begingroup
\raggedbottom
\section{Examples of Learning Patches}
\label{app:learning-patches}

Each example identifies the previous rule and the method introduced by the patch.

\definecolor{PatchBeforeHeading}{HTML}{F2DAD7}
\definecolor{PatchBeforeBody}{HTML}{FCF4F3}
\definecolor{PatchBeforeText}{HTML}{8A3D38}
\definecolor{PatchChangeHeading}{HTML}{DCECE2}
\definecolor{PatchChangeBody}{HTML}{F1F7F3}
\definecolor{PatchChangeText}{HTML}{285D42}
\newcommand{\LearningPatchExample}[6]{\par\addvspace{11pt}\noindent
  \begin{minipage}{\linewidth}
    \subsection{#3: #2}\label{#1}
    \setlength{\tabcolsep}{9pt}\renewcommand{\arraystretch}{1.1}\begin{tabular}{>{\columncolor{PatchBeforeBody}\raggedright\arraybackslash}p{\dimexpr0.35\linewidth-2\tabcolsep\relax}>{\columncolor{PatchChangeBody}\raggedright\arraybackslash}p{\dimexpr0.65\linewidth-2\tabcolsep\relax}}
      \multicolumn{2}{p{\dimexpr\linewidth-2\tabcolsep\relax}}{\cellcolor{ReportAccent!8}\rule[-5pt]{0pt}{20pt}\textbf{Patch type:}\enspace #4} \\
      \cellcolor{PatchBeforeHeading}\rule[-4pt]{0pt}{19pt}\textbf{\textcolor{PatchBeforeText}{Before}} &
      \cellcolor{PatchChangeHeading}\textbf{\textcolor{PatchChangeText}{Change}} \\
      \rule{0pt}{14pt}#5 & \rule{0pt}{14pt}#6 \\[7pt]
    \end{tabular}
  \end{minipage}\par
}

\LearningPatchExample{app:patch-s2}
  {Check evidence before naming cell types}
  {\ClothoLibrary{}}
  {Cell annotation rules}
  {The scoring step wrote its highest-scoring candidate directly as the final cell label.}
  {Split annotation into candidate selection and evidence review. Scores propose labels; observed markers, competing identities and tissue context determine whether to confirm them. Record the evidence for each final label. If evidence is insufficient, retain a supported broader label or an unresolved status, and defer only comparisons that need the finer identity.}

\LearningPatchExample{app:patch-s4}
  {Keep valid samples during data cleaning}
  {\ClothoLibrary{}}
  {Data cleaning rules}
  {Cleaning rules kept only samples shared by the data and sample records. Removal was a fallback for unresolved data problems.}
  {Replace automatic filtering with a matching check: verify unique sample identifiers, list unmatched samples and resolve the mapping before alignment. Distinguish measured zeros from missing values. Apply an agreed, scientifically justified cleaning rule; if none exists, retain the source data and pause only the analysis that needs that decision.}

\LearningPatchExample{app:patch-d1}
  {Continue useful work after a failure}
  {\ClothoLibrary{}}
  {Task recovery rules}
  {Recovery guidance focused on reloading saved outputs. Data or environment failures triggered a blanket stop, without checking which other steps depended on the failure.}
  {Add two rules to the Library. \textit{Before reuse,} check that saved outputs are readable and compare their recorded inputs and parameters with the current task; rebuild missing, outdated or unverifiable results and their dependent steps. \textit{When blocked,} identify which steps need the unavailable input, environment or result. Stop those steps and continue independent, authorised work through existing supported tools.}

\LearningPatchExample{app:patch-d2}
  {Refresh results when inputs change}
  {\ClothoEngine{}}
  {Dependency checks}
  {Completed steps could be skipped based on their success status, even when an input had changed.}
  {Add a check for changes to declared inputs. Record the inputs used by a step and compare them with current inputs before and after execution. A mismatch invalidates the affected results; missing, failed or outdated upstream work blocks dependent steps until it is refreshed.}

\LearningPatchExample{app:patch-d3}
  {Keep the user's latest edits}
  {\ClothoEngine{}}
  {Result update checks}
  {Saving a run's updates checked whether it was still active, but did not check for edits made since it started.}
  {Add a check immediately before saving: compare the current analysis with the version the run started from. If edits are found, block the old run from saving and require the affected steps to be rerun using the edited analysis.}
\endgroup

\end{document}